%% file: main.tex
\documentclass[10pt,twocolumn,letterpaper]{article}

\usepackage{cvpr}              

\usepackage[T1]{fontenc}
\usepackage{graphicx}
\usepackage{capt-of}
\usepackage{booktabs}
\usepackage{colortbl}
\definecolor{rankFirst}{HTML}{93C7A0}
\definecolor{rankSecond}{HTML}{C0DFC7}
\definecolor{rankThird}{HTML}{E4F1E7}
\usepackage{multirow}
\newcommand{\poorparagraph}[1]{\noindent\textbf{{#1}.}}
\input{preamble}
\definecolor{cvprblue}{rgb}{0.21,0.49,0.74}
\usepackage[pagebackref,breaklinks,colorlinks,allcolors=cvprblue]{hyperref}
\hypersetup{pdfpagelayout=SinglePage,pdfstartview=Fit}

\def\confName{CVPR}
\def\confYear{2027}

\title{Beyond Correspondence: Cross-View Robot State\\Geometric Similarity from VGGT-$\Omega$}

\author{%
Tsun-Yi Yang\textsuperscript{1}\quad
Ishan Khatri\textsuperscript{2,3}\quad
Michael Arthur Leopold Pearce\textsuperscript{1}\\
Jarrod Lewis Williams\textsuperscript{1}\quad
Thomas J. Cashman\textsuperscript{1}\\[0.5em]
\textsuperscript{1}Graphcore\quad
\textsuperscript{2}StackAV\quad
\textsuperscript{3}University of Toronto
}

\begin{document}
\raggedbottom
\maketitle
\suppressfloats[t]
\begin{figure}[t]
  \centering
  \includegraphics[width=\columnwidth]{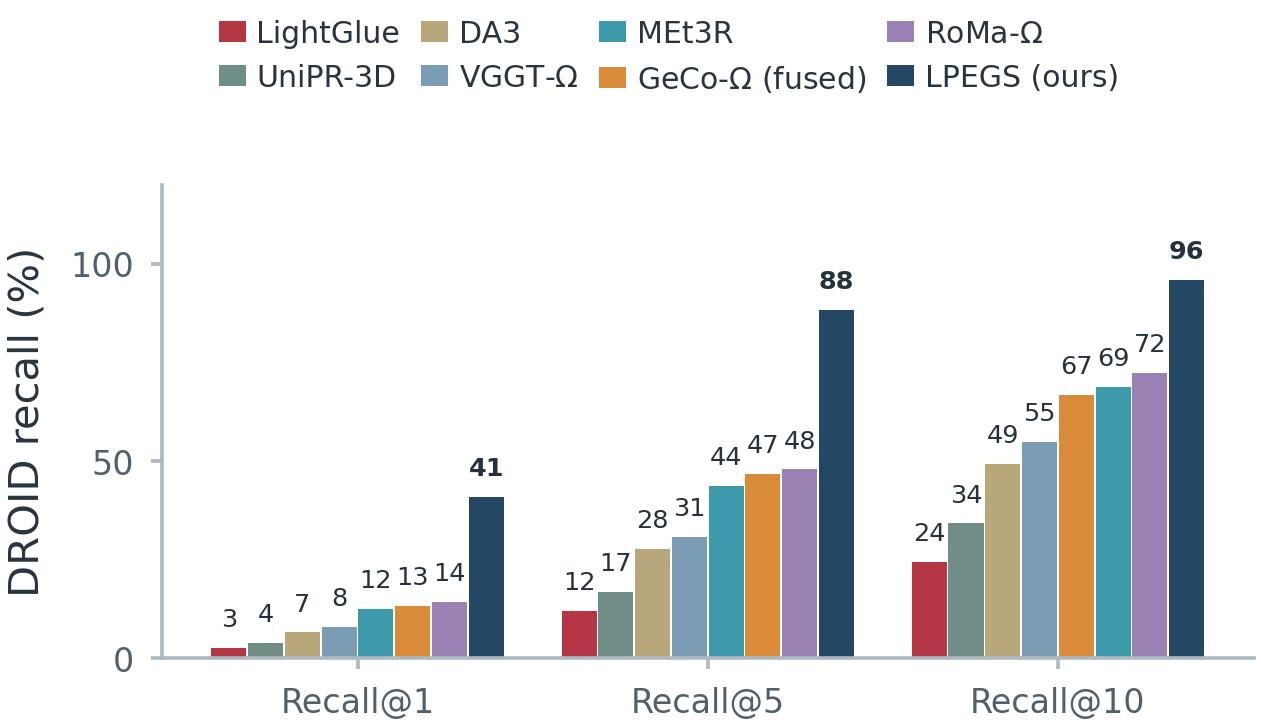}
  \caption{\textbf{Zero-shot cross-view robot state ranking.}
DROID dataset on 1,300 queries across 13 labs,
without target adaptation.  Given a query image, different methods provide ranking scores for retrieving the most similar state image. LPEGS reaches 40.85/88.15/95.77\% for Recall@1/5/10
versus 14.15/47.85/72.23\% for RoMa-$\Omega$: a $2.9\times$ improvement from $14.15\% \rightarrow 40.85\%$.}
  \label{fig:teaser}
\end{figure}
\begin{figure*}[t]
  \centering
  \includegraphics[width=\textwidth]{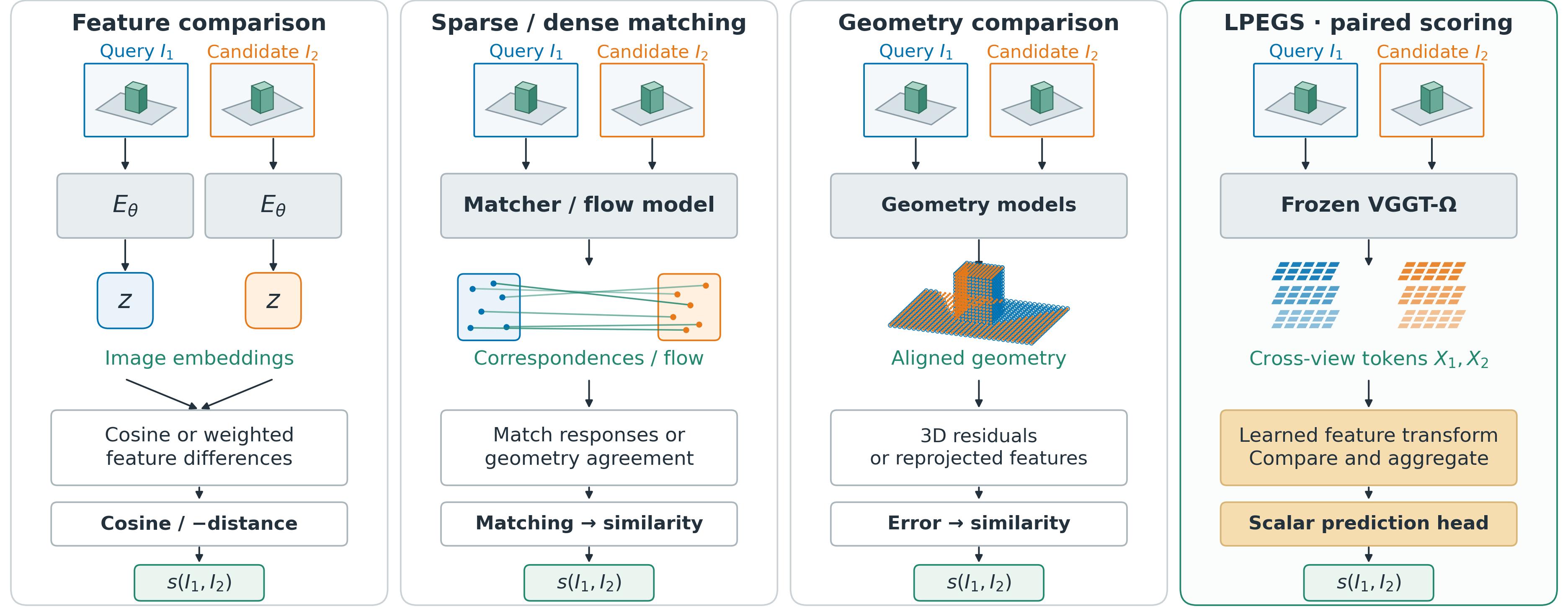}
  \caption{\textbf{Four ways to score cross-view observation similarity for robot state ranking.}
  Global retrieval methods often rely on encoding each image into a single embedding. Local matching uses
  correspondences or flow to establish consistency measure in sparse or dense way. Geometry foundation model predict depth map and poses to reconstruct structure for aligning geometric agreement.
  LPEGS jointly encodes the pair, learns to transform its features, and
  aggregates feature differences for a scalar geometric similarity prediction.}
  \label{fig:retrieval_architectures}
\end{figure*}
\begin{figure*}[t]
  \centering
  \includegraphics[width=0.98\textwidth]{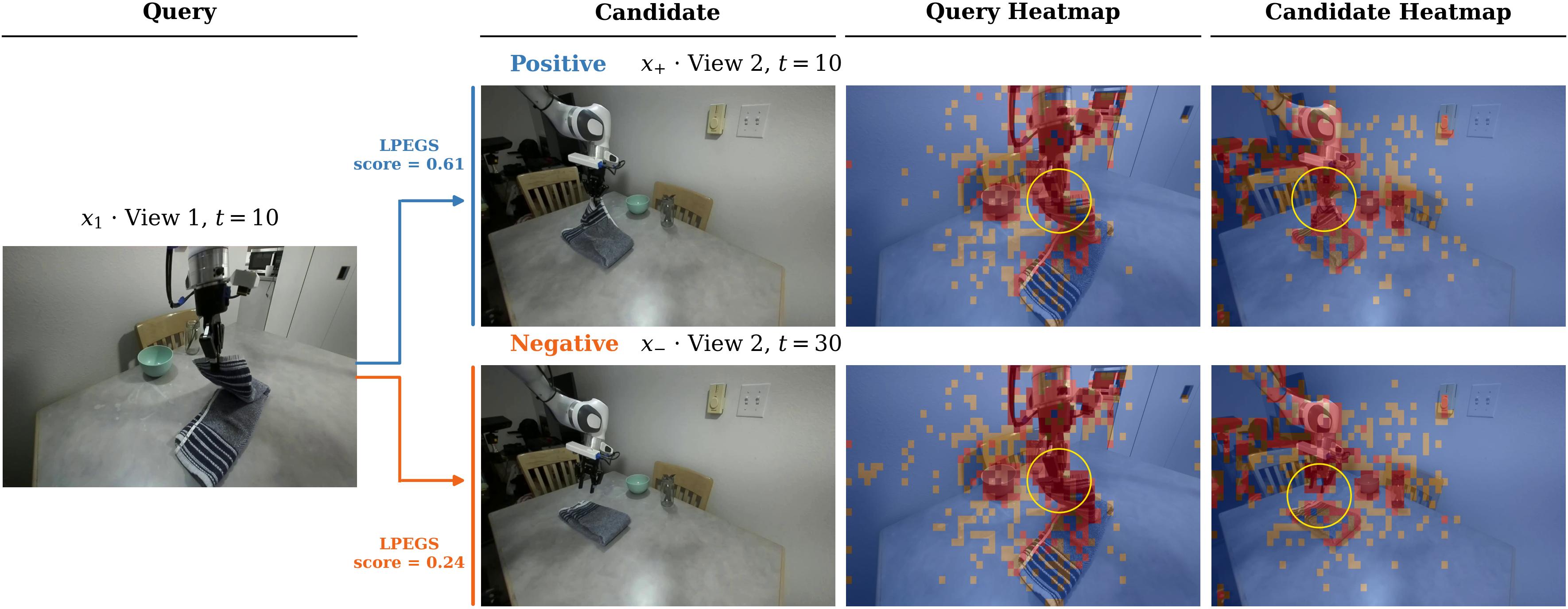}
  \caption{\textbf{Cross-view comparison for a deformable towel.}
A qualitative example pair from DROID~\cite{khazatsky2024droid} dataset. We compare a query frame View 1 with a candidate View 2 at synchronized time (top row, high consistency) and at an offset time (bottom row, low consistency). The heatmaps derived from the pre-pooling transformation (red is high, blue is low) show that the largest contributions come from the robot, its end effector, the towel, and other tabletop objects. Despite being trained on rigid objects, the highlighted area generalizes to deformable objects such as a towel.
}
  \label{fig:gate_transfer}
  \label{fig:fabric_pairs}
  \vspace{-8pt}
\end{figure*}
\input{sec/0_abstract}
\input{sec/1_intro}
\input{sec/2_related_work}
\input{sec/3_method}

\input{sec/4_experiment}

\input{sec/5_conclusion}
\clearpage
\input{sec/6_llm_usage}
{
    \small
    \bibliographystyle{ieeenat_fullname}
    \bibliography{main}
}


\end{document}

%% file: sec/0_abstract.tex
\begin{abstract}

In robotic manipulation, task success often hinges on fine-grained geometric detail, which motivates a consistency measure that is invariant to viewpoint and imaging conditions yet sensitive to changes in scene configuration, object pose, and contact state.
A straightforward strategy is to compute consistency from learned depth or dense correspondence maps. However, because these are aggregated over the whole image without isolating an object of interest, fine foreground detail is diluted and static backgrounds inflate the score.

We observe that pretrained {VGGT-$\Omega$} features contain strong evidence of geometric consistency or the lack thereof, particularly for dynamic objects such as robots, allowing us to learn geometric-state similarity with only lightweight supervision.
Thus we propose learned perceptual geometric-state similarity (LPEGS), a compact comparator that extracts salient information from frozen VGGT-$\Omega$ features.
Controlled experiments on synthetic data characterize the sensitivity of LPEGS to physical changes with controlled viewpoint and lighting variation. LPEGS transfers zero-shot across robot recordings, camera viewpoints, and scene appearances, and generalizes beyond rigid object manipulation.
These results show that pretrained geometric transformers encode features suited to geometric consistency, and that our lightweight, learned feature selector can successfully isolate them.

\end{abstract}

%% file: sec/1_intro.tex
\section{Introduction}
\label{sec:intro}

State-of-the-art correspondence and reconstruction models can align images across substantial viewpoint changes, while providing little or no information on whether images have the geometric consistency required for alignment.
However, in robot manipulation tasks such as synthetic data generation and success detection, fine-grained geometric consistency is critical.
We can align images and compare aligned features, but predicted depth or correspondence models apply indiscriminately across query images, allowing static backgrounds to dominate any inconsistency in foreground details. Comparing robot observations therefore requires sensitivity to local physical changes with tolerance to viewpoint and appearance variation.

Geometric foundation models offer a promising representation for this problem. VGGT~\cite{Wang_2025_CVPR} consolidates camera, depth, and point prediction into a feed-forward transformer that jointly processes multiple views. VGGT-$\Omega$~\cite{wang2026vggtomega} scales this approach through larger supervised and unlabeled datasets, register-based information exchange, and improved modeling of dynamic scenes. Related models explore permutation-equivariant reconstruction in Pi3~\cite{wang2025pi}, depth--ray prediction in DA3~\cite{lin2025depthanything3}, and metric reconstruction in MapAnything~\cite{keetha2026mapanything}. These models provide reusable geometry-aware representations.

Geometric foundation models also support explicit comparison between different views. GeCo~\cite{gu2026geco} combines geometric predictions with correspondence evidence, while MEt3R~\cite{Asim_2025_CVPR} uses predicted geometry to align features before comparison. Matchers such as RoMa-$\Omega$~\cite{nordstrom2026romaomega} and UFM~\cite{zhang2025ufm} estimate cross-camera correspondences, but matching methods do not distinguish background and target robot and its state which makes similarity ambiguous. Here, \emph{state} denotes the observed robot and object configuration, including pose, articulation, and deformation.

An alternative is to compare feature representations directly. LPIPS~\cite{Zhang_2018_CVPR} learns perceptual comparison from AlexNet~\cite{krizhevsky2012imagenet} or VGG~\cite{simonyan2015very} features. 
One can also encode images with retrieval embedding methods which compare images through a single global descriptor, aggregating local features via learned pooling or optimal transport (NetVLAD~\cite{arandjelovic2016netvlad}; UniPR-3D~\cite{deng2026unipr3d}). However, aggregation is also their limitation as small changed regions are averaged away relative to the unchanged tokens that dominate the feature.

Our hypothesis is that pre-trained features from a geometry foundation model can be used for comparison without relearning reconstruction. We therefore learn a per-token transformation of the frozen VGGT‑$\Omega$ features, applied before aggregation, so that a small changed region can outweigh the unchanged majority. Our method \textbf{Learned perceptual geometric-state similarity (LPEGS)} uses contrastive learning to efficiently learn these per-token transformations along with a compact scoring head for robust ranking estimation, and outperforms the state-of-the-art methods (Figure~\ref{fig:teaser}).

Our contributions are:
\begin{itemize}
    \item \textbf{A learned cross-view comparison framework.}
    LPEGS adapts frozen joint geometric representations into scalar
    comparisons using state-pair contrastive learning and a small trainable comparator ensemble. It requires no explicit depth or correspondence supervision, and transfers from rigid objects to deformable objects.
    \item \textbf{Controlled diagnostics of sensitivity.}
    We analyse the effect of independent appearance, viewpoint, and mixtures of conditions within different LPEGS variants. Additionally, we propose \textbf{ManiSkill-GC}, a synthetically-generated dataset with varied object and arm/gripper configurations, lighting, and camera angles with up to $90^\circ$ separation, in order to analyse the sensitivity of our method. We release the dataset for use by other researchers.
    \item \textbf{Zero-shot transfer to diverse robotics tasks.}
    Without adaptation, LPEGS generalizes to synchronized-target retrieval and temporal ordering on DROID~\cite{khazatsky2024droid}, and cross-camera physical-state discrimination on RH20T~\cite{fang2023rh20t}. These evaluations cover diverse robots, labs, and camera configurations. We further evaluate LPEGS as a rollout quality metric for Cosmos 3~\cite{nvidia2026cosmos3}, showing that it penalizes severe robot-arm distortions despite preserved backgrounds, highlighting a clear qualitative advantage.
\end{itemize}

%% file: sec/2_related_work.tex
\section{Related Work}
\label{sec:related_work}

Comparing geometric/physical states across views requires separating changes in
observation from changes in the scene. Figure~\ref{fig:retrieval_architectures}
organizes approaches into 4 categories: \textbf{feature comparison},
\textbf{sparse or dense matching}, \textbf{geometry comparison}, and
\textbf{paired scoring} to achieve this.

\paragraph{Feature comparison.}
Representations learned from standard image recognition tasks can be effectively adapted for visual similarity scoring. AlexNet~\cite{krizhevsky2012imagenet} and VGG~\cite{simonyan2015very} provide pretrained features for this purpose.
Perceptual losses~\cite{johnson2016perceptual} compare fixed VGG features;
LPIPS~\cite{Zhang_2018_CVPR} learns channel weights, and
DreamSim~\cite{fu2023dreamsim} adapts representations to human similarity judgments. In general, these appearance-based scores lack the inductive bias required to represent geometric and physical state similarity.
Task specific embedding models can also support place retrieval~\cite{arandjelovic2016netvlad,deng2026unipr3d}, manipulation~\cite{nair2022r3m,ma2023vip,ma2023liv}, video self-supervised learning~\cite{murlabadia2026vjepa21}, and robot experience retrieval~\cite{dipalo2024dinobot,lin2024flowretrieval,memmel2025strap}.
VBench and VBench++~\cite{huang2024vbench,huang2024vbenchpp} use DINO and CLIP
features for subject and background consistency. The closest one to our method is TCN~\cite{sermanet2018tcn} which brings simultaneous views
together while separating nearby temporal states. 

\paragraph{Sparse or dense matching.}
Correspondence tests agreement through local keypoint matches across views.
D2-Net~\cite{dusmanu2019d2net} jointly learns detection and description;
UR2KiD~\cite{yang2020ur2kid} unifies both with retrieval without local
correspondence supervision. R2D2~\cite{revaud2019r2d2} learns repeatable,
reliable features. Sparse matching~\cite{lindenberger2023lightglue}, dense
matching~\cite{edstedt2024roma,nordstrom2026romaomega}, and flow-based matching~\cite{zhang2025ufm} provide correspondences for consistency measures.
TSED~\cite{yu2023tsed} thresholds symmetric epipolar distances;
Cosmos~\cite{nvidia2025cosmos} evaluates SuperPoint~\cite{detone2018superpoint}--LightGlue~\cite{lindenberger2023lightglue} matches
using Sampson error~\cite{sampson1982fitting}. GeCo~\cite{gu2026geco} bridges matching and geometry:
it compares UFM~\cite{zhang2025ufm} flow with VGGT\cite{Wang_2025_CVPR} depth- and camera-induced motion and
incorporates depth-reprojection disagreement.

\paragraph{Geometry comparison.}
One can also use explicit geometric reconstruction alignment as a consistency test.
VGGT~\cite{Wang_2025_CVPR} sets a standard for geometric foundation models with depth and pose prediction, and the subsequent works including VGGT-$\Omega$~\cite{wang2026vggtomega},
DA3~\cite{lin2025depthanything3}, Pi3~\cite{wang2025pi}, and
MapAnything~\cite{keetha2026mapanything} provide geometry for point-cloud
comparison. D4RT~\cite{zhang2026d4rt} extends reconstruction to temporal tracking.
MEt3R~\cite{Asim_2025_CVPR} uses predicted geometry to align
learned image features across multiple views before comparing them.
WorldScore~\cite{duan2025worldscore} evaluates
3D consistency through dense reprojection errors from DROID-SLAM.
These approaches make geometric alignment part of the scoring procedure.

\paragraph{Paired scoring.}
We introduce paired scoring as a fourth category in this comparison:
learning similarity directly from jointly encoded geometric features.
GeCo is closely related through its joint geometric encoding, but scores
explicit geometric residuals. LPEGS learns token-level transformations
and a scalar readout over frozen features using state-pair supervision without decoding geometry or computing reprojection errors at scoring time. Our experiment show LPEGS generalize from rigid body in training to unseen deformable object response (Figure~\ref{fig:fabric_pairs}), and zero-shot transfer to multiple diverse datasets.


%% file: sec/3_method.tex
\section{Method}
\label{sec:method}

In this section, we describe how to train LPEGS, from compares image pairs by passing frozen geometric features (tokens), through a light weight transformation block, and then a learned scalar scoring head with contrastive learning.



\begin{figure}[t]
  \centering
  \includegraphics[width=\columnwidth]{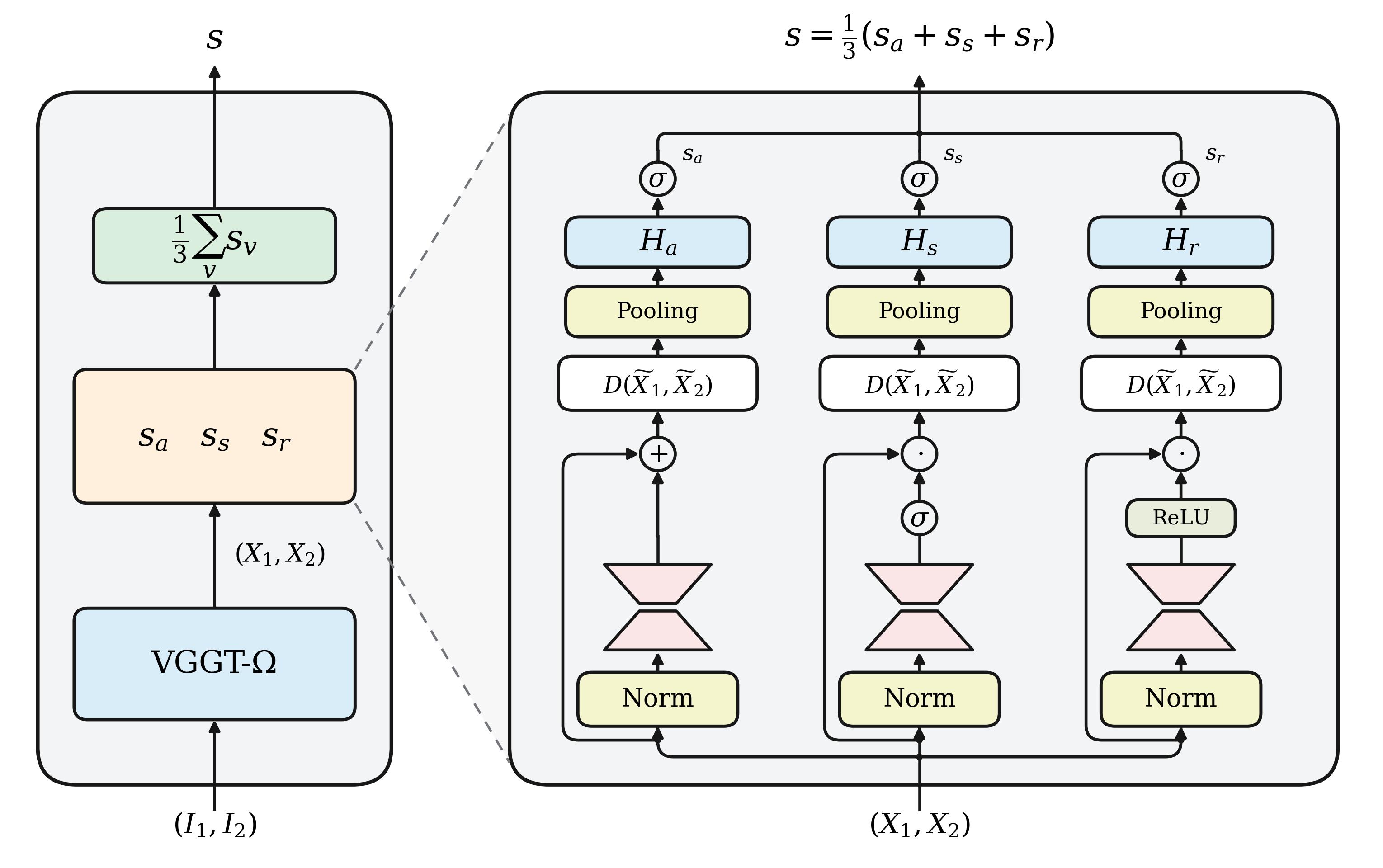}
  \caption{\textbf{LPEGS ensemble.} Shared frozen features feed
  independent comparators (expanded right), whose scores are averaged.
  Pink: bottleneck MLPs; blue: scoring heads.}
  \label{fig:lpegs_method}
  \vspace{-8pt}
\end{figure}

\subsection{Paired geometric features}
Given images $I_1$ and $I_2$, the frozen joint encoder $E$ returns paired features $(X_1,X_2)=E(I_1,I_2)$. Each input image has 24 blocks each with spatial image patch tokens and 16 register tokens which we refer to as the two token \textbf{families} in the following sections. Only the transformation and scalar scoring head are learned. Because both views influence each representation, features are computed for pairs rather than independently. The scoring head is symmetric for fixed features, but the joint encoder need not be invariant to view order. In order to obtain robustness, we swap inputs with probability $0.5$ during training. However at inference time we follow the query-first convention.

\subsection{Tokenwise feature transformation}
Given the frozen VGGT-$\Omega$ tokens, we desire an architecture that can extract useful features such as foreground, moving objects etc. We therefore adopt a Squeeze-and-Excitation inspired block \cite{hu2019squeeze} as a token transform. For a single token $x$, the transform $h(x)$ consists of bottleneck MLP layers {$\text{Linear}(\text{ReLU}(\text{Linear}(\text{LayerNorm}(x))))$ that squeeze 2048 dimensional features down to 8 and then back to 2048. This $h(x)$ can then be used to squeeze (dampen) and excite (amplify) token channels through one of three branches, each equipped with its own independently learned parameters: 
\begin{equation}
 \phi(x)=
 \begin{cases}
 x+h(x), & \text{additive},\\
 x\odot\sigma(h(x)), & \text{sigmoid},\\
 x\odot\mathrm{ReLU}(h(x)), & \text{ReLU}.
 \end{cases}
 \label{eq:lpegs_variants}
\end{equation}
Here $\odot$ denotes elementwise (Hadamard) multiplication and $\sigma(u) = (1+e^{-u})^{-1}$ is the sigmoid function. We apply $\phi$ independently to each token in $X_i$, using the same MLP weights for all 24 VGGT-$\Omega$ blocks and both token families, Figure~\ref{fig:lpegs_method} illustrates the three branches.


\input{sec/table_source_conditions}

\input{sec/table_state_sensitivity}

\subsection{Token pooling and scalar scoring head}


After the feature-transformation block, we compare the two images by computing
the elementwise squared difference between corresponding tokens. These
discrepancies are pooled independently for each transformer block and token
family.

Let $\widetilde{X}_i^{(b,f)}=\phi(X_i^{(b,f)})$, where
$b\in\{1,\ldots,24\}$ denotes the transformer block. The index $f$ denotes
the token family, either spatial or register. We define the elementwise squared
discrepancy as $D(A,B)=(A-B)^{\odot 2}$. The pooled discrepancy for block $b$ and token family $f$ is
\begin{equation}
    e_{\phi}^{(b,f)}
        =\operatorname{Pool}\!\left(
            D\!\left(\widetilde{X}_1^{(b,f)},
                     \widetilde{X}_2^{(b,f)}\right)
          \right) \in\mathbb{R}^{2048}.
    \label{eq:pooled-discrepancy}
\end{equation}
The scoring head $H$ takes the $24\times 2$ tokens as input and returns a scalar. It first applies a family-specific linear layer to all 24 layer tokens
reducing $2048$ to $8$ dimensions, followed by ReLU activation. 
The resulting $24\times 2 \times 8-$dimensional vector is then flattened and passed through a learned linear layer. 
The corresponding similarity score is $s_{\phi}(I_1,I_2)=\sigma\!\left(H(e_{\phi})\right)$,
where $\sigma$ denotes the sigmoid function.
This entire transformation + scoring block is repeated 3 times with the 3 different $\phi$ variants (additive, sigmoid, ReLU) and the final score is an average of the three as shown in Figure~\ref{fig:lpegs_method}.


\input{sec/table_droid}
\subsection{Contrastive post-training}

During training two image pairs are used, one positive sample $p$, and one negative $n$. The query image $q$ is the same for both pairs, and in the positive sample a different image with the same state/geometry is used while negative example varies in small state/geometric differences. 

Let $s^+=s(q,p)$ and $s^-=s(q,n)$ denote the positive and negative similarity scores. Training with InfoNCE loss with one positive and one negative, the loss is
\begin{equation}
 \mathcal L_{\mathrm{NCE}}=
 -\log\frac{\exp(s^+/\tau)}{\exp(s^+/\tau)+\exp(s^-/\tau)}.
 \label{eq:training_loss}
\end{equation}
with $\tau=0.05$. 

To verify our proposed architecture effectiveness, we also train two different source-trained VGGT-$\Omega$ control variants. An identity control without any pre-pooling transformation, and an embedding control using simple MLP projection and embedding with cosine similarity instead of the scoring regression head (similar to TCN~\cite{sermanet2018tcn}). Both controls train with the same data and the same contrastive loss as the main model. Each source dataset carries the same weight in the loss, and we draw no in-batch negatives. The encoder stays frozen throughout, and training needs no segmentation masks, depth, or correspondence labels. More implementation details in Sec.~\ref{sec:implementation}.


%% file: sec/table_source_conditions.tex
\begin{table}[t]
\centering
\caption{\textbf{Source-condition validation.} ROC-AUC (\%) on 22,000 pairs. The tag App./View/Mix are for appearance/viewpoint/both. Bold marks each row's best result.}
\label{tab:source_conditions}
\begingroup
\footnotesize
\setlength{\tabcolsep}{2pt}
\renewcommand{\arraystretch}{0.82}
\setlength{\aboverulesep}{0.15ex}
\setlength{\belowrulesep}{0.2ex}
\begin{tabular*}{\columnwidth}{@{\extracolsep{\fill}}llrrrrr@{}}
\toprule
Dataset & Cond. & \shortstack{Identity\\control} & Additive & Sigmoid & ReLU & Ensemble \\
\midrule
\multirow{3}{*}{ManiSkill-GC} & App. & 53.29 & \cellcolor{rankThird}78.06 & 59.60 & \cellcolor{rankSecond}79.04 & \cellcolor{rankFirst}\textbf{83.63} \\
 & View & 51.37 & \cellcolor{rankSecond}72.05 & 64.06 & \cellcolor{rankFirst}\textbf{75.92} & \cellcolor{rankThird}71.99 \\
 & Mix & 50.28 & \cellcolor{rankFirst}\textbf{62.56} & 57.04 & \cellcolor{rankThird}61.00 & \cellcolor{rankSecond}61.73 \\
\midrule
CARLA & App. & 71.82 & \cellcolor{rankFirst}\textbf{99.84} & 82.81 & \cellcolor{rankThird}99.70 & \cellcolor{rankSecond}99.80 \\
\midrule
\multirow{3}{*}{Virtual KITTI~2} & App. & \cellcolor{rankThird}98.83 & 97.93 & 85.99 & \cellcolor{rankFirst}\textbf{99.75} & \cellcolor{rankSecond}99.01 \\
 & View & 97.29 & \cellcolor{rankThird}98.30 & \cellcolor{rankFirst}\textbf{99.73} & 97.16 & \cellcolor{rankSecond}99.36 \\
 & Mix & 80.66 & \cellcolor{rankThird}93.95 & 82.23 & \cellcolor{rankSecond}95.30 & \cellcolor{rankFirst}\textbf{95.99} \\
\midrule
\multirow{3}{*}{RoboLight} & App. & 99.18 & \cellcolor{rankFirst}\textbf{99.99} & \cellcolor{rankThird}99.95 & \cellcolor{rankThird}99.95 & \cellcolor{rankSecond}99.98 \\
 & View & 47.11 & \cellcolor{rankFirst}\textbf{95.42} & 86.46 & \cellcolor{rankThird}93.45 & \cellcolor{rankSecond}95.31 \\
 & Mix & 43.14 & \cellcolor{rankFirst}\textbf{95.63} & 85.45 & \cellcolor{rankThird}94.27 & \cellcolor{rankSecond}95.23 \\
\midrule
\multicolumn{2}{l}{Mean} & 69.72 & \cellcolor{rankThird}91.12 & 80.74 & \cellcolor{rankSecond}91.24 & \cellcolor{rankFirst}\textbf{91.80} \\
\bottomrule
\end{tabular*}
\endgroup

\end{table}

%% file: sec/table_state_sensitivity.tex
\begin{table*}[t]
\centering
\caption{\textbf{Recognizing physical changes across viewpoints and lighting.}
Ordering accuracy (\%) measures how often each method scores an unchanged state
above a changed one. Different columns show the size or
type of state change and the angle between query and target cameras.
In each column, green shades indicate the top three
values, bold marks the best, and red marks the worst.}
\label{tab:state_sensitivity}
\begingroup
\renewcommand{\arraystretch}{0.78}
\setlength{\aboverulesep}{0.1ex}
\setlength{\belowrulesep}{0.15ex}
\footnotesize
\setlength{\tabcolsep}{2pt}
\begin{tabular*}{\textwidth}{@{\extracolsep{\fill}}lrrrrrrrrrrrrrrrrr@{}}
\toprule
\multirow{2}{*}{Method} & \multicolumn{4}{c}{1--5\,mm} & \multicolumn{4}{c}{5--20\,mm} & \multicolumn{4}{c}{20--50\,mm} & \multicolumn{4}{c}{Arm/gripper} & \multirow{2}{*}{Mean} \\
\cmidrule(lr){2-5}\cmidrule(lr){6-9}\cmidrule(lr){10-13}\cmidrule(lr){14-17}
 & $0^\circ$ & $30^\circ$ & $60^\circ$ & $90^\circ$ & $0^\circ$ & $30^\circ$ & $60^\circ$ & $90^\circ$ & $0^\circ$ & $30^\circ$ & $60^\circ$ & $90^\circ$ & $0^\circ$ & $30^\circ$ & $60^\circ$ & $90^\circ$ & \\
\midrule
RoMa-$\Omega$~\cite{nordstrom2026romaomega} & \cellcolor{rankFirst}\textbf{91.7} & 54.2 & \textcolor{red}{16.7} & \cellcolor{rankThird}54.2 & \cellcolor{rankFirst}\textbf{100.0} & \cellcolor{rankFirst}\textbf{100.0} & 50.0 & \textcolor{red}{18.8} & \cellcolor{rankFirst}\textbf{100.0} & \cellcolor{rankFirst}\textbf{100.0} & 70.8 & \textcolor{red}{6.2} & \cellcolor{rankFirst}\textbf{100.0} & \cellcolor{rankThird}70.1 & 51.4 & 40.3 & 64.02 \\
GeCO-$\Omega$ (fused)~\cite{gu2026geco} & 45.8 & \cellcolor{rankFirst}\textbf{87.5} & \cellcolor{rankThird}50.0 & \cellcolor{rankSecond}58.3 & 81.2 & \cellcolor{rankThird}93.8 & \textcolor{red}{37.5} & 54.2 & \cellcolor{rankSecond}95.8 & \cellcolor{rankFirst}\textbf{100.0} & 83.3 & 70.8 & 68.8 & \cellcolor{rankFirst}\textbf{85.4} & 49.3 & 41.0 & 68.92 \\
DA3~\cite{lin2025depthanything3} & \textcolor{red}{41.7} & \cellcolor{rankThird}70.8 & 37.5 & 41.7 & 43.8 & 70.8 & 62.5 & \cellcolor{rankThird}60.4 & 70.8 & \cellcolor{rankSecond}89.6 & 81.2 & \cellcolor{rankSecond}81.2 & 52.8 & \cellcolor{rankSecond}70.8 & 51.4 & 52.8 & 61.24 \\
VGGT-$\Omega$~\cite{wang2026vggtomega} & 54.2 & 54.2 & \cellcolor{rankThird}50.0 & 45.8 & 72.9 & 56.2 & 56.2 & 41.7 & \textcolor{red}{68.8} & \cellcolor{rankThird}75.0 & \cellcolor{rankThird}87.5 & 35.4 & 56.2 & 55.6 & \cellcolor{rankThird}68.1 & 52.1 & 58.12 \\
MapAnything V1.1~\cite{keetha2026mapanything} & \textcolor{red}{41.7} & 54.2 & 33.3 & 50.0 & \textcolor{red}{41.7} & 35.4 & 45.8 & 37.5 & 72.9 & 68.8 & 60.4 & 39.6 & \textcolor{red}{45.8} & 65.3 & \textcolor{red}{44.4} & \textcolor{red}{36.8} & \textcolor{red}{48.35} \\
Pi3~\cite{wang2025pi} & 45.8 & 54.2 & 41.7 & \textcolor{red}{33.3} & 62.5 & 77.1 & 54.2 & 27.1 & \cellcolor{rankThird}89.6 & \cellcolor{rankFirst}\textbf{100.0} & \cellcolor{rankSecond}95.8 & 58.3 & 50.7 & 52.1 & 56.2 & 44.4 & 58.94 \\
\midrule
Identity control & 58.3 & 45.8 & \cellcolor{rankThird}50.0 & \cellcolor{rankFirst}\textbf{62.5} & \cellcolor{rankThird}85.4 & \textcolor{red}{25.0} & 45.8 & \cellcolor{rankFirst}\textbf{66.7} & \cellcolor{rankFirst}\textbf{100.0} & \textcolor{red}{56.2} & \textcolor{red}{56.2} & 58.3 & 68.8 & 53.5 & 54.9 & 57.6 & 59.07 \\
LPEGS (additive) & \cellcolor{rankSecond}87.5 & 66.7 & \cellcolor{rankFirst}\textbf{70.8} & 50.0 & \cellcolor{rankFirst}\textbf{100.0} & \cellcolor{rankSecond}97.9 & \cellcolor{rankSecond}79.2 & 41.7 & \cellcolor{rankFirst}\textbf{100.0} & \cellcolor{rankFirst}\textbf{100.0} & \cellcolor{rankFirst}\textbf{100.0} & 64.6 & \cellcolor{rankThird}93.8 & 68.8 & \cellcolor{rankFirst}\textbf{79.9} & \cellcolor{rankSecond}70.8 & \cellcolor{rankThird}79.47 \\
LPEGS (sigmoid) & \cellcolor{rankThird}79.2 & \textcolor{red}{37.5} & \cellcolor{rankThird}50.0 & \cellcolor{rankThird}54.2 & \cellcolor{rankSecond}97.9 & 75.0 & 47.9 & 54.2 & \cellcolor{rankFirst}\textbf{100.0} & \cellcolor{rankFirst}\textbf{100.0} & \cellcolor{rankThird}87.5 & \cellcolor{rankThird}79.2 & 88.2 & \textcolor{red}{48.6} & 59.7 & 49.3 & 69.27 \\
LPEGS (ReLU) & \cellcolor{rankFirst}\textbf{91.7} & \cellcolor{rankSecond}79.2 & \cellcolor{rankSecond}62.5 & 50.0 & \cellcolor{rankFirst}\textbf{100.0} & \cellcolor{rankSecond}97.9 & \cellcolor{rankThird}70.8 & \cellcolor{rankSecond}62.5 & \cellcolor{rankFirst}\textbf{100.0} & \cellcolor{rankFirst}\textbf{100.0} & \cellcolor{rankFirst}\textbf{100.0} & \cellcolor{rankFirst}\textbf{89.6} & \cellcolor{rankSecond}98.6 & 68.1 & 64.6 & \cellcolor{rankFirst}\textbf{72.2} & \cellcolor{rankFirst}\textbf{81.73} \\
LPEGS (ensemble) & \cellcolor{rankSecond}87.5 & 66.7 & \cellcolor{rankFirst}\textbf{70.8} & \cellcolor{rankThird}54.2 & \cellcolor{rankFirst}\textbf{100.0} & \cellcolor{rankSecond}97.9 & \cellcolor{rankFirst}\textbf{81.2} & 52.1 & \cellcolor{rankFirst}\textbf{100.0} & \cellcolor{rankFirst}\textbf{100.0} & \cellcolor{rankFirst}\textbf{100.0} & 75.0 & \cellcolor{rankSecond}98.6 & 69.4 & \cellcolor{rankSecond}72.9 & \cellcolor{rankThird}69.4 & \cellcolor{rankSecond}80.99 \\
\bottomrule
\end{tabular*}
\endgroup
\vspace{-15pt}
\end{table*}

%% file: sec/table_droid.tex
\begin{table*}[t]
  \centering
  \caption{\textbf{Zero-shot cross-view state retrieval on DROID.} We tested the zero-shot transfer ability with DROID dataset including 13 different labs and report Recall@k with ROC-AUC.
  I/J: independent/joint encoding.
  Ord measures accuracy over motion-filtered within-episode ordering.
  Green shades mark the top three, and red marks minimum accuracy, per column.}
  \label{tab:droid_full_retrieval}
  \begingroup
  \renewcommand{\arraystretch}{0.76}
  \fontsize{9}{9}\selectfont
  \setlength{\tabcolsep}{1pt}
  \setlength{\aboverulesep}{0.3ex}
  \setlength{\belowrulesep}{0.4ex}
  \newsavebox{\droidresultsbox}
  \sbox{\droidresultsbox}{%
  \begin{tabular*}{0.78\textwidth}{@{\extracolsep{\fill}}c@{\hspace{3pt}}|@{\hspace{3pt}}lllccrrrrr@{}}
    \toprule
    \multicolumn{2}{c}{\multirow[c]{2}{*}[-2pt]{Method}} & \multirow[c]{2}{*}[-2pt]{Model} & \multirow[c]{2}{*}[-2pt]{Backbone}
    & \multicolumn{2}{c}{Encoding}
    & \multirow[c]{2}{*}[-2pt]{R@1} & \multirow[c]{2}{*}[-2pt]{R@5} & \multirow[c]{2}{*}[-2pt]{R@10}
    & \multirow[c]{2}{*}[-2pt]{\shortstack{ROC\\AUC}} & \multirow[c]{2}{*}[-2pt]{Ord.} \\
    \cmidrule(lr){5-6}
    \multicolumn{1}{c}{} & & & & I & J & & & & & \\

    \midrule
    \multirow[c]{15}{*}[-5pt]{\rotatebox{90}{\shortstack{\textit{Published}\\\textit{baselines}}}} & \multirow{6}{*}{\rotatebox{90}{\fontsize{6.7}{7}\selectfont Features}} & LPIPS--AlexNet~\cite{Zhang_2018_CVPR} & AlexNet & $\checkmark$ & & 2.77 & 12.54 & 24.62 & 65.67 & 51.00 \\
     &  & LPIPS--VGG~\cite{Zhang_2018_CVPR} & VGG-16 & $\checkmark$ & & 2.62 & 13.46 & 26.08 & 64.83 & 53.08 \\
     &  & NetVLAD~\cite{arandjelovic2016netvlad} & VGG-16 & $\checkmark$ & & 4.92 & 21.46 & 39.77 & 77.16 & 52.31 \\
     &  & UniPR-3D~\cite{deng2026unipr3d} & VGGT/DINOv2 & $\checkmark$ & & 3.92 & 16.85 & 34.15 & 72.20 & 51.23 \\
     &  & DINOBot-style~\cite{dipalo2024dinobot} & DINO-B/8 & $\checkmark$ & & 6.31 & 28.46 & 47.00 & 79.45 & 52.62 \\
     &  & STRAP (state)~\cite{memmel2025strap} & DINOv2-B & $\checkmark$ & & 5.15 & 25.92 & 45.38 & 79.91 & 52.23 \\
    \cmidrule(lr){2-11}
     & \multirow{5}{*}{\rotatebox{90}{\fontsize{6.7}{7}\selectfont Geometry}} & MEt3R~\cite{Asim_2025_CVPR} & MASt3R/DINO & & $\checkmark$ & 12.46 & 43.69 & 68.77 & 86.93 & 63.69 \\
     &  & DA3~\cite{lin2025depthanything3} & ViT-g & & $\checkmark$ & 6.54 & 27.77 & 49.15 & 86.04 & 52.54 \\
     &  & VGGT-$\Omega$~\cite{wang2026vggtomega} & VGGT-$\Omega$ & & $\checkmark$ & 7.85 & 30.69 & 54.69 & 86.05 & 54.69 \\
     & & Pi3~\cite{wang2025pi} & ViT-L & & $\checkmark$ & 6.85 & 28.62 & 50.62 & 82.77 & 57.77 \\
     & & MapAnything V1.1~\cite{keetha2026mapanything} & DINOv2-g & & $\checkmark$ & 7.54 & 32.15 & 54.23 & 82.82 & 57.92 \\
    \cmidrule(lr){2-11}
     & \multirow{4}{*}{\rotatebox{90}{\fontsize{6.7}{7}\selectfont Matching}} & LightGlue~\cite{lindenberger2023lightglue} & SuperPoint & $\checkmark$ & & 2.62 & 11.92 & 24.38 & 69.36 & 50.77 \\
     &  & RoMa-$\Omega$~\cite{nordstrom2026romaomega} & VGGT-$\Omega$/VGG & & $\checkmark$ & 14.15 & 47.85 & 72.23 & 88.55 & 65.62 \\
     &  & GeCo (fused)~\cite{gu2026geco} & VGGT/UFM & & $\checkmark$ & 10.31 & 43.46 & 67.62 & 87.27 & 68.38 \\
     &  & GeCo-$\Omega$ (fused)~\cite{gu2026geco} & VGGT-$\Omega$/UFM & & $\checkmark$ & 13.31 & 46.69 & 66.69 & 88.24 & 74.69 \\
    \midrule
    \multirow[c]{8}{*}[-2pt]{\rotatebox{90}{\shortstack{\textit{Source-trained}\\\textit{comparisons}}}} & \multirow{3}{*}{\rotatebox{90}{\fontsize{6.7}{7}\selectfont Features}} & Embedding control & VGGT-$\Omega$ & $\checkmark$ & & 3.31 & 12.26 & 22.52 & 61.46 & 51.77 \\
     &  & Embedding control & DINOv3-L & $\checkmark$ & & 2.54 & 11.31 & 20.69 & 61.88 & \textcolor{red}{49.15} \\
     &  & Embedding control & VGGT-$\Omega$ & & $\checkmark$ & 18.62 & 37.29 & 43.93 & 66.64 & 76.12 \\
    \cmidrule(lr){2-11}
     & \multirow{5}{*}{\rotatebox{90}{\fontsize{6.7}{7}\selectfont Scoring}} & Identity control & VGGT-$\Omega$ & & $\checkmark$ & \textcolor{red}{2.15} & \textcolor{red}{9.31} & \textcolor{red}{16.54} & \textcolor{red}{54.38} & 55.00 \\
     & & LPEGS (additive) & VGGT-$\Omega$ & & $\checkmark$ & \cellcolor{rankSecond}38.31 & \cellcolor{rankSecond}85.62 & \cellcolor{rankSecond}95.23 & \cellcolor{rankSecond}95.42 & \cellcolor{rankThird}84.23 \\
     & & LPEGS (sigmoid) & VGGT-$\Omega$ & & $\checkmark$ & 33.23 & 74.23 & 86.38 & 91.18 & \cellcolor{rankSecond}84.31 \\
     & & LPEGS (ReLU) & VGGT-$\Omega$ & & $\checkmark$ & \cellcolor{rankThird}36.77 & \cellcolor{rankThird}82.62 & \cellcolor{rankThird}91.54 & \cellcolor{rankThird}94.38 & 84.00 \\
     & & LPEGS (ensemble) & VGGT-$\Omega$ & & $\checkmark$ & \cellcolor{rankFirst}\textbf{40.85} & \cellcolor{rankFirst}\textbf{88.15} & \cellcolor{rankFirst}\textbf{95.77} & \cellcolor{rankFirst}\textbf{96.10} & \cellcolor{rankFirst}\textbf{85.31} \\
    \bottomrule
  \end{tabular*}
  }
  \resizebox{\textwidth}{!}{%
  \shortstack[b]{\fontsize{9.01667}{10}\selectfont\textbf{DROID labs}\\[2pt]%
\includegraphics[height=\dimexpr\ht\droidresultsbox+\dp\droidresultsbox\relax]{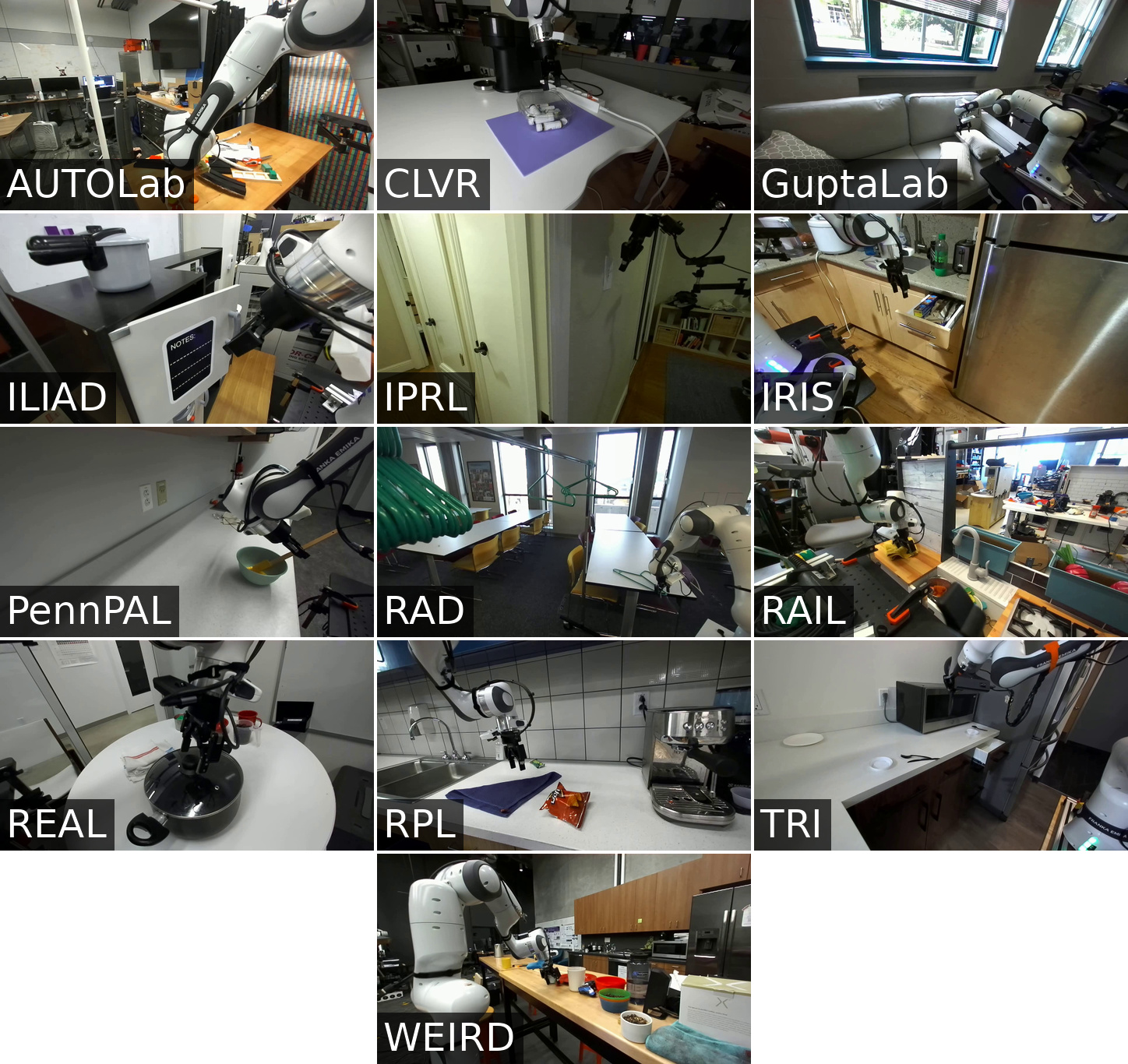}}\hspace{0.012\textwidth}%
  \raisebox{\dp\droidresultsbox}{\usebox{\droidresultsbox}}%
  }
  \endgroup
\vspace{-20pt}
\end{table*}

%% file: sec/4_experiment.tex
\input{sec/table_rh20t}
\section{Experiments}
\label{sec:experiments}

This section describes the training and evaluation setup, then reports results on the branch analysis, zero-shot transfer, and on world-model rollouts. We first compare the $\phi$ branches per source and per perturbation type (appearance, viewpoint, and mixture in Table~\ref{tab:source_conditions}), then isolate physical state changes under controlled camera and lighting variation (Table~\ref{tab:state_sensitivity}). We next evaluate zero-shot ranking without fine-tuning on DROID, sampled from 13 labs, and on RH20T, sampled from seven robot configurations. Finally, we score Cosmos~3 rollouts against ground-truth frames at matching timestamps, which tests whether the metric flags rollout failures that appearance-based metrics do not.

\subsection{Training data and held-out splits}
\label{sec:training_data}

LPEGS trains on four source datasets providing 110,000 training and 22,000 held-out validation pairs. Positive pairs share the underlying geometry and differ only in visual factors such as camera pose and lighting. Negative pairs depict changed physical states, including changes within a single scene. 
Control perturbations come in three kinds: appearance pairs keep the camera fixed, viewpoint pairs keep illumination fixed, and mixed pairs vary both. 


\poorparagraph{ManiSkill-GC}
ManiSkill-GC is a controlled manipulation dataset we build from 100 PickCube trajectories in ManiSkill~\cite{tao2025maniskill3}. Rendering 1,679 saved states from 20 viewpoints under four lighting recipes yields 134,320 images. Training uses 40,000 pairs from 76 trajectories, with exact-state positives and negatives defined by cube or joint motion. The 8,000 held-out pairs come from independent simulations in physical 3D-room backgrounds, which shifts both background and motion relative to the training scenes.

\poorparagraph{Additional datasets}
Three further datasets contribute 70,000 training and 14,000 held-out pairs.
CARLA/LAIA~\cite{contreras2026laia} supplies simulated autonomous vehicle data with weather variation through 10,000 training and 2,000 held-out pairs, with negatives checked against actor motion.
Virtual KITTI~2~\cite{cabon2020vkitti2} contributes 20,000 and 4,000 pairs,  similarly provide simulated autonomous vehicle data varying the viewpoint across synchronized cameras together with the weather, with negatives verified from tracked vehicle state.
RoboLight~\cite{jin2026robolight} brings in real external and wrist-camera observations under recorded and interpolated lighting, with 40,000 training and 8,000 held-out pairs. All 4 datasets were trained together and validated in independent control conditions.

\subsection{Branch analysis on the held-out split}
\label{sec:branch_analysis}

Table~\ref{tab:source_conditions} reports ROC-AUC over the 22,000 held-out pairs, broken down by source dataset and by perturbation type. The identity control compares VGGT-$\Omega$ tokens directly isolating what the representation alone supplies; Additive, Sigmoid and ReLU each apply one pre-pooling transformation~$\phi$, and the ensemble averages the three scores.

\poorparagraph{Viewpoint variation separates branches}
All scorers, including the identity control, can separate unchanged from changed state when limited to appearance variation. 
The control collapses under viewpoint variation, falling to 47.11\% on RoboLight viewpoint and 43.14\% on mixed pairs, whereas ReLU reaches 93.45\% and 94.27\%. This suggests that VGGT-$\Omega$ features are more insensitive to illumination than to viewpoint, which is where the pre-pooling transformations~$\phi$ pay off.

\poorparagraph{Branch fit varies by source}
No branch wins everywhere, consistent with the branches learning complementary cues. For example, additive variant performs strongly in most cases but falls short in ManiSkill-GC. While ReLU and Sigmoid variants complements in ManiSkill-GC and VKITTI2 cases. The ensemble reaches 91.80\% AUC, above every individual branch. 

\subsection{Controlled sensitivity study}
\label{sec:sensitivity}

Table~\ref{tab:state_sensitivity} reports ordering accuracy. Out of 720 comparisons shown come from two scenes, four camera poses and four lighting conditions, using held-out images from the validation rooms. Each query is scored against unchanged and changed targets that share camera pose and lighting, while the query uses different lighting and may differ in viewpoint. Columns group comparisons by object translation (1--5\,mm, 5--20\,mm and 20--50\,mm) or arm/gripper configuration change, crossed with the query--target camera angle.

\poorparagraph{Geometric models degrade at wide angles}
VGGT-$\Omega$~\cite{wang2026vggtomega}, DA3~\cite{lin2025depthanything3}, Pi3~\cite{wang2025pi} and MapAnything V1.1~\cite{keetha2026mapanything} all lose accuracy as the query angle grows. Point-cloud alignment weakens and static background geometry dominates the comparison. This is expected due to the nature of 3d reconstruction training often only consider consecutive frames input with no focus target (e.g. robot). Without further tuning, the geometric model cannot fully leverage the feature information. Therefore, geometric baselines respond unevenly to viewpoint changes. Their mean ordering accuracies range from 48.35\% to 61.24\%, close to or below the identity control’s 59.07\%.

\poorparagraph{Correspondence scoring degrades at wide angles}
RoMa-$\Omega$ is perfect at close range, holding 100\% on 5--20\,mm block displacements at both $0^\circ$ and $30^\circ$ view angles, then collapses to 6.2\% at $90^\circ$ within the 20--50\,mm band. Under the same challenging conditions, LPEGS (ReLU) performs the best at 89.6\% accuracy and LPEGS (ensemble) achieves 75.0\%.
LPEGS thus better distinguishes larger displacements across distant views, although fine-grained changes remain challenging.


\begin{figure}[t]
  \centering
  \includegraphics[width=\columnwidth]{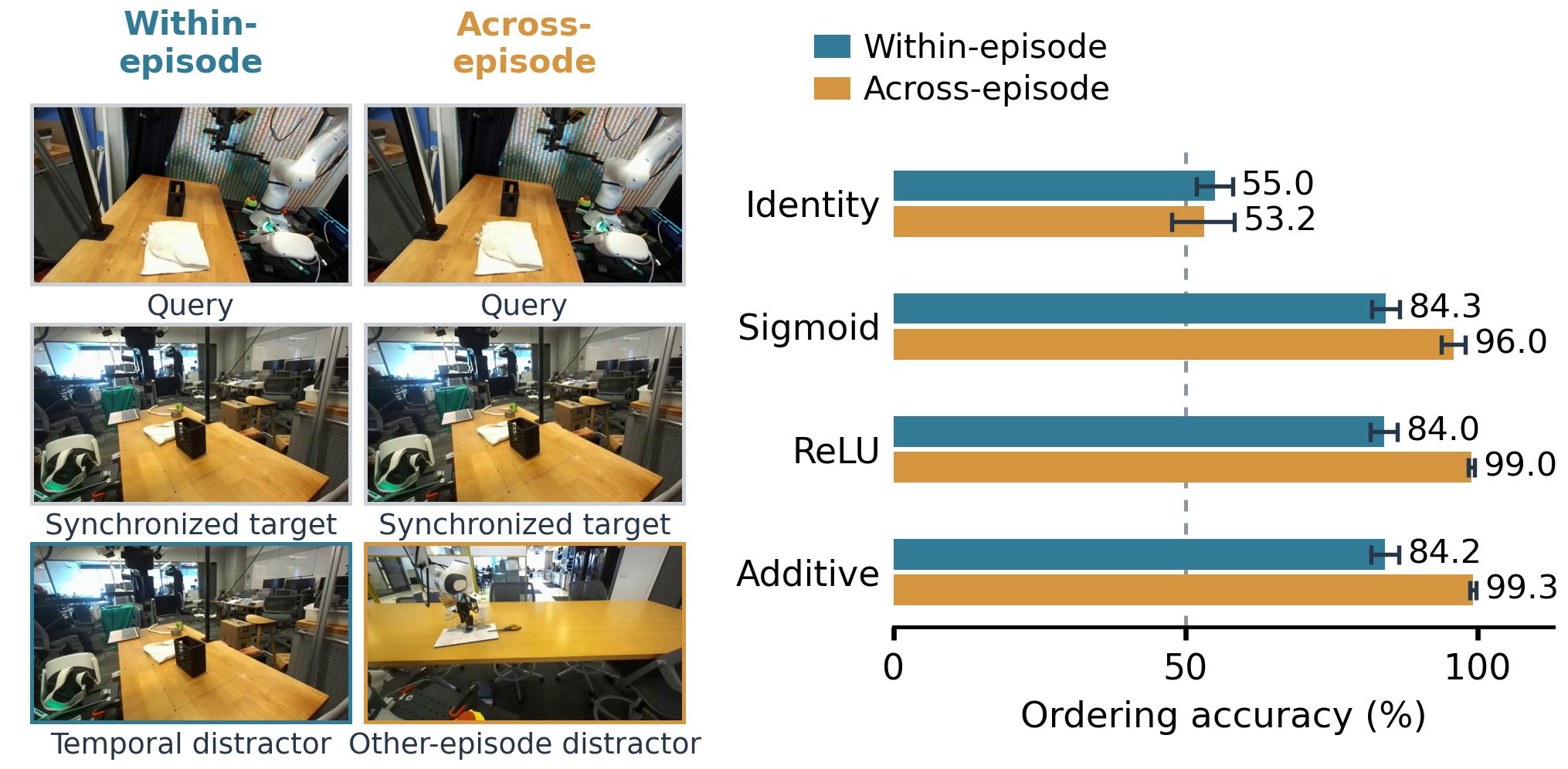}
  \caption{\textbf{Mode analysis.}
  We tested the synchronized targets versus temporal distractors (\textbf{within-episode}) and targets versus sampled other-episode distractors (\textbf{across-episode}) with 1,300 queries. Dash line represents pure chance.}
  \label{fig:identity_failure}
  \vspace{-8pt}
\end{figure}

\subsection{Zero-shot evaluation and results}
\label{sec:zero_shot_evaluation}

To test generalization, we evaluate zero-shot cross-view state retrieval on DROID, spanning 13 labs, and on RH20T, spanning seven robot configurations. Neither dataset is used for training or tuning of any kind.

\poorparagraph{Zero-shot evaluation datasets}
We sample 130 episodes from all 13 evaluated labs in DROID~\cite{khazatsky2024droid}: AUTOLab, CLVR, GuptaLab, ILIAD, IPRL, IRIS, PennPAL, RAD, RAIL, REAL, RPL, TRI and WEIRD. Ten episodes per lab and ten queries per episode yield 1,300 queries and 130,000 image-pair comparisons. Each query is compared against a fixed 100-image gallery holding one positive synchronized image, and 99 negatives consisting of 19 images from the same episode and 80 images form other-episode candidates. We report Recall@$k$, with exact-score ties averaged and labs weighted equally, together with pooled ROC-AUC.

We also sample 140 episodes across seven configurations from RH20T~\cite{fang2023rh20t}: Flexiv (cfg1--2), UR5 (cfg3--4), Franka (cfg5) and KUKA (cfg6--7). Each configuration contributes ten shared tasks with two episodes per task. Nine queries per episode yield 1,260 queries and 126,000 image-pair comparisons, using the same 100-candidate gallery composition as DROID. Within each configuration we compute ROC-AUC with the synchronized target as positive and the remaining candidates as negatives.

\poorparagraph{Analysis on DROID}
\label{sec:training_protocol}
In Table~\ref{tab:droid_full_retrieval}, LPEGS outperforms both geometry- and correspondence-based scores. The ensemble reaches 40.85\% Recall@1, compared with 14.15\% for RoMa-$\Omega$ and 18.62\% for the source-trained joint VGGT-$\Omega$ embedding control. The embedding control already achieves 76.12\% within-episode ordering, yet its Recall@10 is 43.93\%, versus 95.77\% for the ensemble. Similarly, identity control performs poorly among all axes. Thus, contrastive learning alone does not ensure strong robot state retrieval.

For the source-trained VGGT-$\Omega$ embedding control, switching from independent to joint encoding improves DROID Recall@1 from 3.31\% to 18.62\% and within-episode ordering from 51.77\% to 76.12\%  in Table~\ref{tab:droid_full_retrieval}, highlighting the value of pair-conditioned features. For DROID ordering, it uses motion-filtered temporal alternatives (2--15\,cm end-effector motion or gripper change). LPEGS exceeds GeCo-$\Omega$ among all the variants, supporting improved state discrimination. 

Figure~\ref{fig:identity_failure} shows that the identity control achieves only 55.0\% within-episode and 53.2\% across-episode ordering accuracy, close to the 50\% chance level. Even observations from different episodes remain difficult to rank. This suggests that a learned scoring head alone is insufficient to exploit the frozen features, supporting the use of learned per-token transformation before pooling.

\poorparagraph{Analysis on RH20T}
In Table~\ref{tab:rh20t_configurations}, the ensemble achieves 91.22\% mean ROC-AUC on RH20T, compared with 76.45\% for the joint embedding control and 86.36\% for GeCo-$\Omega$. The gap supports learning a scalar state comparison rather than relying on embedding similarity, even when both share jointly encoded geometric features. The ensemble also exceeds ReLU, the strongest individual branch, by 1.01 points, and branch strengths again vary across configurations, as on ManiSkill-GC. Ensembling the branches produces the highest mean AUC and lower variation than any individual branch, yielding the best zero-shot transfer.

Together, the DROID and RH20T evaluations confirm that LPEGS outperforms both direct feature-embedding and plain identity control along with all the state-of-the-art baselines in a zero-shot fashion.

\begin{figure}[t]
  \centering
  \includegraphics[width=\columnwidth]{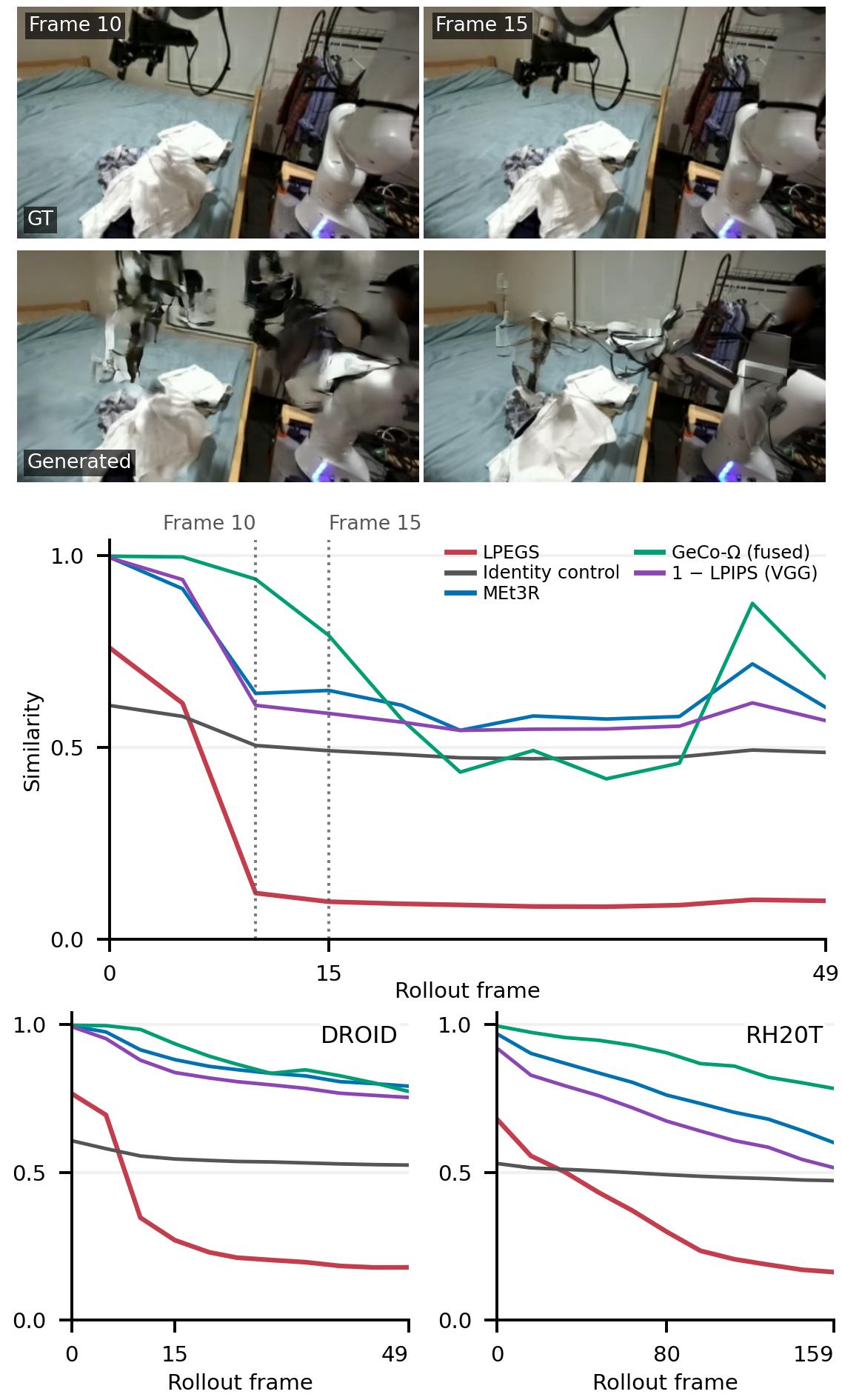}
  \caption{\textbf{Rollout examples and aggregate score responses.}
  Top: recorded (GT) and generated frames from one DROID rollout.
  Middle: its score responses, with vertical dotted guides marking the
  selected frames. Bottom: mean responses on DROID and RH20T under the protocols in
  Sec.~\ref{sec:rollout_responses}.}
  \label{fig:rollout_similarity}
  \vspace{-10pt}
\end{figure}

\subsection{Illustrative rollout score responses}
\label{sec:rollout_responses}
We also test whether the metric flags Cosmos~3~\cite{nvidia2026cosmos3} rollout failures without further training: 50 Cosmos~3-Nano rollouts from DROID~\cite{khazatsky2024droid}, averaged over 11 timestamps through frame 49, and 580 fixed-view RH20T~\cite{fang2023rh20t} sequences from 96 cfg5 scenes at 11 timestamps through frame 159.

While MEt3R~\cite{Asim_2025_CVPR} were originally benchmarked on consecutive $(t, t+1)$ pairs to measure reference-free consistency, here, we evaluate all methods—including MEt3R and GeCo-$\Omega$—under a unified reference-based protocol that compares generated rollout frames against ground-truth observations at identical timestamps $(I_t^{\text{gen}}, I_t^{\text{GT}})$ given short initial conditioning context. Same-timestamp comparison directly isolates how each metric responds to rollout failures. A reliable metric should score true state agreement highly while sharply penalizing incorrect state transitions (e.g., fine-grained manipulation errors, spurious camera) and visual hallucinations.


Figure~\ref{fig:rollout_similarity} shows why this distinction matters perceptually: the arm loses its coherent structure (clear hallucinations for human eyes) while the background stays recognizable, so a viewer assessing manipulation would still call this a failure. LPEGS match that judgment, at roughly 0.12 similarity at frame 10 and 0.10 at frame 15, whereas the higher baseline scores may instead reflect background agreement (MEt3R, GeCo, LPIPS). Whether a metric tracks task-relevant structure thus depends on its design and training, which we leave for future work on verifying generated video and world models.

\input{sec/implementation_details}

%% file: sec/table_rh20t.tex
\begin{table*}[t]
\centering
\caption{\textbf{Zero-shot cross-camera state retrieval RH20T.}
 ROC-AUC (\%) across seven configurations along with Mean and Std. summarize configuration-level AUCs. Green shades mark the top three values per column (higher ROC-AUC, lower Std.); bold marks the best. See Sec.~\ref{sec:zero_shot_evaluation} for the evaluation protocol.}
\label{tab:rh20t_configurations}
\begingroup
\scriptsize
\setlength{\tabcolsep}{2pt}
\renewcommand{\arraystretch}{0.92}
\newsavebox{\rhresultsbox}
\sbox{\rhresultsbox}{\resizebox{0.63\textwidth}{!}{%
\begin{tabular}{@{}lrrrrrrrrr@{}}
\toprule
Method & cfg1 & cfg2 & cfg3 & cfg4 & cfg5 & cfg6 & cfg7 & Mean & Std. \\
\midrule
LPEGS (ensemble) & \cellcolor{rankFirst}\textbf{92.33} & \cellcolor{rankFirst}\textbf{95.35} & \cellcolor{rankSecond}88.93 & \cellcolor{rankSecond}89.00 & \cellcolor{rankFirst}\textbf{92.03} & \cellcolor{rankSecond}92.26 & \cellcolor{rankSecond}88.61 & \cellcolor{rankFirst}\textbf{91.22} & \cellcolor{rankFirst}\textbf{2.30} \\
LPEGS (ReLU) & 90.26 & \cellcolor{rankSecond}94.23 & 85.92 & \cellcolor{rankThird}87.59 & \cellcolor{rankSecond}91.00 & \cellcolor{rankFirst}\textbf{92.35} & \cellcolor{rankFirst}\textbf{90.13} & \cellcolor{rankSecond}90.21 & \cellcolor{rankSecond}2.58 \\
LPEGS (sigmoid) & 74.07 & \cellcolor{rankThird}92.43 & \cellcolor{rankFirst}\textbf{94.74} & 82.54 & \cellcolor{rankThird}89.66 & \cellcolor{rankThird}89.88 & \cellcolor{rankThird}87.34 & \cellcolor{rankThird}87.24 & 6.45 \\
GeCo-$\Omega$ (fused) & \cellcolor{rankThird}90.36 & 89.48 & \cellcolor{rankThird}88.23 & \cellcolor{rankFirst}\textbf{90.71} & 87.11 & 85.41 & 73.22 & 86.36 & 5.63 \\
RoMa-$\Omega$ & 89.67 & 87.69 & \cellcolor{rankThird}88.23 & 86.51 & 88.53 & 88.95 & 73.12 & 86.10 & 5.38 \\
LPEGS (additive) & \cellcolor{rankSecond}90.51 & 89.49 & 76.28 & 79.90 & 84.95 & 87.76 & 81.39 & 84.32 & 4.93 \\
MEt3R & 87.13 & 86.15 & 82.53 & 80.30 & 84.24 & 80.62 & 64.85 & 80.83 & 6.95 \\
VGGT-$\Omega$ & 86.33 & 86.07 & 82.49 & 80.60 & 82.75 & 79.55 & 62.37 & 80.02 & 7.58 \\
DA3 & 80.35 & 82.35 & 79.14 & 80.37 & 80.07 & 79.00 & 60.65 & 77.42 & 6.92 \\
DINOBot-style & 82.16 & 79.30 & 76.23 & 76.43 & 81.07 & 77.79 & 62.43 & 76.49 & 6.10 \\
Joint embedding control & 80.12 & 79.23 & 77.07 & 65.36 & 76.63 & 75.30 & 81.48 & 76.45 & 4.95 \\
STRAP (state) & 83.51 & 83.08 & 72.00 & 74.57 & 73.55 & 76.35 & 62.85 & 75.13 & 6.53 \\
MapAnything V1.1 & 79.44 & 85.01 & 77.79 & 72.01 & 81.04 & 70.70 & 58.28 & 74.90 & 8.20 \\
NetVLAD & 81.74 & 80.59 & 73.15 & 72.51 & 77.40 & 77.98 & 59.76 & 74.73 & 6.89 \\
LPIPS--VGG & 73.45 & 74.22 & 63.59 & 62.07 & 62.14 & 65.66 & 51.38 & 64.64 & 7.17 \\
LPIPS--AlexNet & 74.76 & 68.72 & 61.87 & 59.79 & 60.90 & 66.52 & 50.65 & 63.32 & 7.08 \\
LightGlue & 62.31 & 56.17 & 63.77 & 56.33 & 50.94 & 67.81 & 58.84 & 59.45 & 5.21 \\
Pi3 & 59.07 & 69.78 & 63.47 & 53.22 & 56.29 & 47.38 & 41.31 & 55.79 & 8.89 \\
UniPR-3D & 50.91 & 51.41 & 53.64 & 52.24 & 59.84 & 58.46 & 50.37 & 53.84 & \cellcolor{rankThird}3.51 \\
Identity control & 35.07 & 44.84 & 41.87 & 27.29 & 38.34 & 44.19 & 39.72 & 38.76 & 5.64 \\
\bottomrule
\end{tabular}
}}
\resizebox{\textwidth}{!}{%
\shortstack[b]{\scriptsize\textbf{RH20T configurations}\\[2pt]%
\includegraphics[height=\dimexpr\ht\rhresultsbox+\dp\rhresultsbox-12pt\relax]{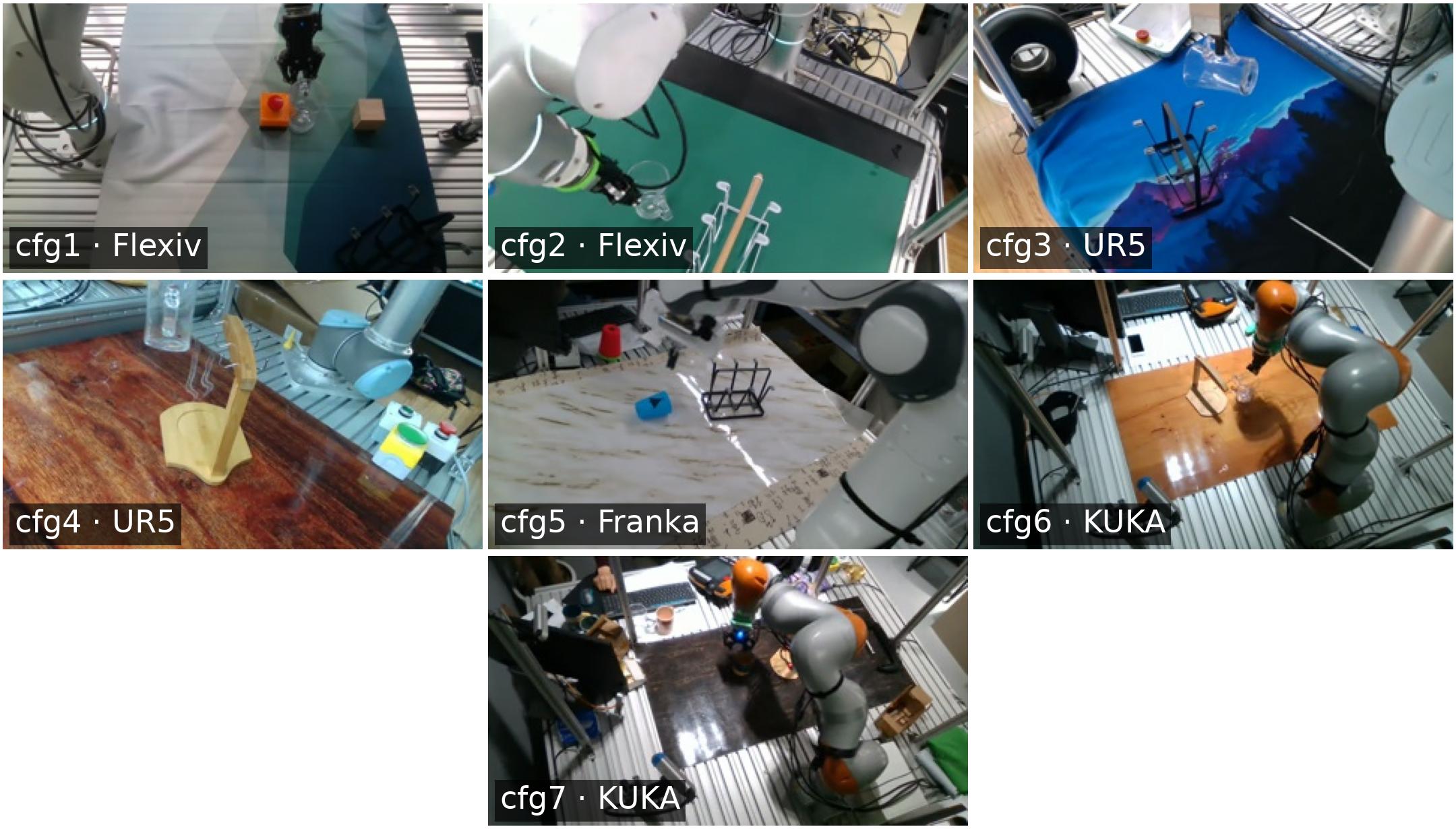}}\hspace{0.02\textwidth}%
\raisebox{\dp\rhresultsbox}{\usebox{\rhresultsbox}}%
}
\endgroup
\vspace{-20pt}
\end{table*}

%% file: sec/implementation_details.tex
\subsection{Implementation details}
\label{sec:implementation}

\noindent\textbf{Training and checkpoint selection.}
The ensemble trains 0.20M parameters (0.068M for each branch trained
alone) on top of frozen VGGT-$\Omega$~\cite{wang2026vggtomega}, 0.018\%
of the 1.144B-parameter backbone. All variants use the 10k-step
checkpoint for a fixed-budget comparison. AdamW runs at learning rate
$10^{-3}$, weight decay 0.01 and 200-step warmup, with a cosine schedule
reaching $10^{-5}$ at 12k steps.

\noindent\textbf{Inputs and evaluation.}
We preserve aspect ratio, sample training short sides of 256 or 512 with
equal probability, fix 512 at evaluation, and cap the long side at 1024
before joint VGGT-$\Omega$ encoding. DROID~\cite{khazatsky2024droid} and
RH20T~\cite{fang2023rh20t} retrieval sources are $1280\times720$ and
$640\times360$; other baselines keep their native preprocessing.

\noindent\textbf{Token pooling.}
Within each backbone block, we average spatial-token differences using padding masks so only valid image regions contribute, and average register-token differences uniformly. The pooled features feed the scoring head.

\noindent\textbf{Feature comparisons.}
LPIPS~\cite{Zhang_2018_CVPR}, NetVLAD~\cite{arandjelovic2016netvlad},
UniPR-3D~\cite{deng2026unipr3d}, DINOBot-style~\cite{dipalo2024dinobot}
and STRAP~\cite{memmel2025strap} score independently encoded images by
feature distance. On image pairs, STRAP takes mean-token Euclidean
distance without temporal alignment and DINOBot-style takes CLS-token
cosine similarity.

\noindent\textbf{Matching comparisons.}
Correspondence baselines reduce matches to a pair score:
LightGlue~\cite{lindenberger2023lightglue} averages accepted-match
confidences, RoMa-$\Omega$~\cite{nordstrom2026romaomega} averages
bidirectional overlap in its fast setting, and
GeCo/GeCo-$\Omega$~\cite{gu2026geco} combines motion and
depth-reprojection residuals on supported regions with UFM-Base
flow~\cite{zhang2025ufm}.

\noindent\textbf{Geometry comparisons.}
DA3~\cite{lin2025depthanything3}, VGGT-$\Omega$~\cite{wang2026vggtomega},
Pi3~\cite{wang2025pi} and MapAnything~\cite{keetha2026mapanything}
use symmetric unsquared Chamfer in the predicted common frame, normalized by retained query median depth, with $4,096$ valid top-half-confidence points per view and no ICP or overlap filtering. MEt3R~\cite{Asim_2025_CVPR}
keeps its native feature comparison over reprojected overlap.

%% file: sec/5_conclusion.tex
\section{Conclusion}
\label{sec:conclusion}

We presented LPEGS, a geometric/physical-state similarity measure learned from frozen geometric features using lightweight transformations and contrasitive learning. Zero-shot cross-view evaluations demonstrate improved DROID retrieval and strong RH20T state discrimination, with complementary branches benefiting from ensemble score fusion. Controlled experiments characterize sensitivity across viewpoint and lighting changes, while rollout examples illustrate responses to structural failures despite preserved backgrounds. These results motivate learned geometric comparison for evaluating and training video generators and guiding robot planning. Future work will investigate whether optimizing LPEGS improves physical consistency and task success, alongside validation against human judgments.

%% file: sec/6_llm_usage.tex
\section*{LLM Usage Statement}
The authors used OpenAI Codex to assist with coding experiments, drafting the paper, and reviewing the drafts.